\documentclass[11pt,a4paper]{article}

\usepackage[T1]{fontenc}
\usepackage{lmodern}
\usepackage[english]{babel}
\usepackage{amsmath,amssymb}
\usepackage{graphicx}
\usepackage{color}
\usepackage{placeins}
\usepackage{float}
\usepackage{booktabs}
\usepackage{tabularx}
\usepackage{array}
\usepackage{natbib}
\usepackage{geometry}
\definecolor{AlfaAzul}{rgb}{0.07,0.27,0.50}
\definecolor{AlfaFondo}{rgb}{0.93,0.95,0.98}

\usepackage{hyperref}
\hypersetup{colorlinks=true, linkcolor=AlfaAzul, citecolor=AlfaAzul, urlcolor=AlfaAzul,
            pdftitle={Alfa 1: Efficient Pretraining of a Small Bilingual Spanish/English Model (Technical Report)},
            pdfauthor={Álvar-Ginés Legaz-Aparicio}}

\newcommand{\InformeVersion}{v1.0}
\newcommand{\InformeFecha}{December 2026}

\usepackage{fancyhdr}
\makeatletter
\renewcommand\section{\@startsection{section}{1}{\z@}%
  {-3.5ex \@plus -1ex \@minus -.2ex}{2.3ex \@plus.2ex}%
  {\normalfont\Large\bfseries\color{AlfaAzul}}}
\renewcommand\subsection{\@startsection{subsection}{2}{\z@}%
  {-3.25ex\@plus -1ex \@minus -.2ex}{1.5ex \@plus .2ex}%
  {\normalfont\large\bfseries\color{AlfaAzul}}}
\renewcommand{\fnum@table}{\textcolor{AlfaAzul}{\textbf{\tablename~\thetable}}}
\renewcommand{\fnum@figure}{\textcolor{AlfaAzul}{\textbf{\figurename~\thefigure}}}
\makeatother

\begin{document}
\thispagestyle{plain}

\noindent{\color{AlfaAzul}\rule{\linewidth}{3pt}}\par
\vspace{4pt}
\noindent{\small\sffamily\color{AlfaAzul}\textbf{TECHNICAL REPORT}\hfill
\InformeVersion\ \textperiodcentered\ \InformeFecha}\par
\vspace{16pt}
\begin{center}
  {\LARGE\bfseries\color{AlfaAzul} Alfa 1: Efficient Pretraining of a Small
  Bilingual Spanish/English Model\par}
  \vspace{6pt}
  {\large\color{AlfaAzul} Design Principles, Training on a Consumer GPU, and
  Evaluation\par}
  \vspace{14pt}
  {\large Álvar-Ginés Legaz-Aparicio\par}
  \vspace{3pt}
  {CIFP Politécnico Cartagena\par}
  {\small\texttt{alvargines.legaz@murciaeduca.es}\par}
\end{center}
\vspace{6pt}

\begingroup
\setlength{\fboxsep}{10pt}
\noindent\colorbox{AlfaFondo}{\parbox{\dimexpr\linewidth-2\fboxsep\relax}{%
\begin{center}\bfseries\color{AlfaAzul} Abstract\end{center}
\vspace{-4pt}
\small
We present Alfa 1, a language model with \textasciitilde520M parameters
trained \textbf{from scratch}---with its own tokenizer, corpus, architecture,
and recipe, without starting from pre-existing weights---with
\textbf{Spanish as the main language of the corpus} and a Llama/Qwen-style
architecture (RoPE, RMSNorm, SwiGLU, GQA). To the best of our knowledge, it is
the first general-purpose model below one billion parameters, with a modern
architecture and an Instruct variant, trained from scratch with Spanish as its
main language: the precedents are the Spanish GPT-2 models of 2020--2021
\citep{gutierrezfandino2022maria}, and today's models at that scale are small
variants of English-dominated multilingual families. This report is written
for readers who want to train their own model: each design
decision---size, tokenizer, corpus mixture, progressive context window, WSD
schedule---is justified by the principle that motivates it and by the data
that support it, and the defects found along the way are documented as well.
We describe the architecture and a three-stage training strategy: warmup, a
WSD stable phase, and a final annealing phase. During this last stage, the
learning rate decreases progressively while, at the same time, the mixture is
enriched with higher-quality sources and high-value content, including code,
mathematical reasoning, and general knowledge. The pretraining budget is 80B
tokens, split into 65B of main pretraining and 15B of annealing, with a final
context length of 8,192 tokens. The evaluation combines standard benchmarks,
an in-house Spanish benchmark, and an analysis of free-form generation; in the
latter, Alfa 1 obtains the highest score in Spanish among the evaluated models
of its scale (6/10 versus 5 for Qwen2.5-0.5B and 3 for Qwen3-0.6B), second
only to Salamandra-2B, a model four times larger. Alfa 1 Instruct is
additionally evaluated on three public benchmarks---IFEval-es, MT-Bench, and
Spanish Bench---alongside a control with a different base model: the
Qwen2.5-0.5B base model fine-tuned with exactly the same corpus and the same
recipe. In that comparison, instruction following barely changes with the
base model, while reading comprehension improves with the base model that has
the larger pretraining budget; with a single control, this
separation is indicative and is not demonstrated. The entire training was
carried out on a single consumer GPU. Given its size, the model fits in the
memory of embedded boards such as the Raspberry Pi and can run offline; it is
intended as a base for autonomous systems and, secondarily, for collaborative
robotics and other embedded systems that interpret instructions in Spanish.

\smallskip
\noindent\textbf{\color{AlfaAzul}Keywords:} small language models, Spanish, pretraining corpus, compute efficiency, instruction tuning, reproducibility.}}
\endgroup

\vspace{8pt}

\section{Introduction}
\label{sec:introduccion}

This report describes \textbf{Alfa 1}, a language model with
\textasciitilde520M parameters trained from scratch with Spanish as its main
language, and \textbf{Alfa 1 Instruct}, its instruction-tuned variant. To the
best of our knowledge, it is the first general-purpose model below one billion
parameters, with a modern architecture and an Instruct variant, trained from
scratch with Spanish as its main language; in the free-form generation
evaluation of \S\ref{sec:nota_juez} it also obtains the highest score in
Spanish among the evaluated models of its scale. The entire training was
carried out on a single consumer GPU.

In recent years, \textbf{open-weight} model families have made it possible to
study, fine-tune, and deploy models outside closed services. The term refers
here to access to the weights and does not presuppose that the data, code,
license, and training process satisfy any single definition of \emph{open
source}. Llama
\citep{dubey2024llama3,meta2024llama32,meta2025llama4}, Qwen
\citep{yang2024qwen25,qwen2025qwen3,qwen2026qwen35,qiu2026qwen38next}, and Gemma
\citep{gemmateam2024gemma,gemmateam2025gemma3,gemmateam2026gemma4}
represent three particularly visible lines. Alongside them, SmolLM2 and
SmolLM3 adopt a data-centric strategy
\citep{allal2025smollm2,bakouch2025smollm3}, MobileLLM studies architectural
decisions specific to models with fewer than one billion parameters and
on-device execution \citep{liu2024mobilellm}, and Salamandra is trained from
scratch for European languages, with Spanish among the main ones
\citep{gonzalez2025salamandra}. These three families are the closest references to
this work in terms of scale, deployment target, or language.

Three axes can be distinguished in this segment: \textbf{size}, which largely
determines memory and inference cost; \textbf{training stage}, which
distinguishes a base model from its variant fine-tuned to follow
instructions; and \textbf{modality}, which determines which inputs and
outputs the model can handle. An Instruct model is not thereby multimodal,
and a VLM may accept images and text but generate only text. In the families
cited, small text-only sizes and multimodal extensions do not coincide.
Llama 3.2 offers 1B and 3B text models, its vision variant starts at 11B, and
Llama 4 moves to mixture-of-experts models with 109B and 400B total
parameters, with no small sizes
\citep{dubey2024llama3,meta2024llama32,meta2025llama4}.
Qwen maintains base and Instruct models from 0.5B (Qwen2.5), 0.6B (Qwen3),
and 0.8B (Qwen3.5); it adds vision and audio in Qwen2.5-VL and Qwen2.5-Omni,
and Qwen3.5 and Qwen3.8-27B are natively multimodal
\citep{bai2025qwen25vl,xu2025qwen25omni,qwen2025qwen3,qwen2026qwen35,qiu2026qwen38next}.
Gemma 3 has a 1B text-only variant and visual input from 4B upwards;
Gemma 4 ranges from 2.3B effective parameters (E2B) to 31B, with vision and
audio at all sizes
\citep{beyer2024paligemma,gemmateam2025gemma3,gemmateam2026gemma4}.
SmolLM2 (135M to 1.7B), SmolLM3 (3B, 11T tokens), and MobileLLM are
text-only families aimed at local deployment
\citep{allal2025smollm2,bakouch2025smollm3,liu2024mobilellm}. Salamandra
releases 2B, 7B, and 40B models, with instruction-tuned and vision variants
derived from the text core \citep{gonzalez2025salamandra}. The multimodal
variants add a vision encoder and a projector to the language model, so their
total cost exceeds that of the text core.

Multimodality broadens the range of possible uses---understanding documents,
images, video, or speech---and vision-language-action models extend the
output all the way to physical commands, as in OpenVLA
\citep{kim2024openvla}. Each modality, however, adds its own data,
components, and evaluation targets. Alfa 1 is restricted to \textbf{text in
and text out}, which concentrates the budget on the corpus and the training
recipe.

The models cited are multilingual, with corpora and development metrics
dominated by English; Salamandra is the exception in terms of language, but
its smallest size is 2B. Below one billion parameters, the available options
(Qwen2.5-0.5B, Qwen3-0.6B, Qwen3.5-0.8B, Llama-3.2-1B, gemma-3-1b) are small
variants of predominantly English multilingual families. The precedents
trained from scratch in Spanish at that scale are the GPT-2 models of
2020--2021, such as those of MarIA \citep{gutierrezfandino2022maria}, which
predate today's architectures and Instruct variants.
\textbf{We are not aware of any general-purpose model at that scale, with a
modern architecture and an Instruct variant, trained from scratch with Spanish
as the main language of the corpus}; Alfa 1 fills that gap. For this reason,
the evaluation combines public Spanish benchmarks, most of them standardized
by IberoBench \citep{baucells2025iberobench}, an in-house benchmark, BCC-ES
(\S\ref{sec:bcc_es}), and the free-form generation evaluation
(\S\ref{sec:nota_juez}).

Alfa 1 is trained on 80B bilingual tokens with a final context length of
8,192 tokens and a WSD (\emph{Warmup-Stable-Decay}) recipe: an initial
warmup, a long stable phase, and a final annealing phase in which the
learning rate decays towards its minimum value while high-quality sources are
over-represented (\S\ref{sec:preentrenamiento}). Other small models have
documented that corpus design, rather than the raw volume of data, largely
determines the outcome at this scale
\citep{gunasekar2023textbooks,allal2025smollm2}.

This process yields \textbf{three reusable checkpoints}. The
\textbf{stable-phase checkpoint} (\S\ref{sec:wsd_stable}) is saved just
before annealing and is the branch from which pretraining can be continued
with more tokens or with a different final mixture, without repeating the
compute already invested. The \textbf{final base model}, which we simply call
\textbf{Alfa 1}, is the result of applying annealing on that branch. Both are
\emph{base} models: they can continue a text in the statistically most likely
way, but neither of them follows instructions. Given ``What is the capital of
France?'', a base model may answer ``Paris'' or continue with a list of
similar questions. Following instructions, sustaining several turns, and
stopping when finished are taught in a later and much lighter stage,
\textbf{instruction tuning} (\emph{supervised fine-tuning}, SFT,
\S\ref{sec:sft}), which trains on instruction--response pairs with the loss
computed only on the response. Its result is the third checkpoint,
\textbf{Alfa 1 Instruct}, the variant that would be used to interact with the
model as an assistant.

The report covers the model architecture (\S\ref{sec:arquitectura}); the
corpus and the three pretraining phases, run on an NVIDIA RTX 5090 GPU for
25 days and 10 hours (\S\ref{sec:preentrenamiento}); the in-house BCC-ES
benchmark and the results of the base model (\S\ref{sec:bancos_evaluacion}
and~\ref{sec:resultados}); and the instruction corpus, the fine-tuning
hyperparameters, and the evaluation of Alfa 1 Instruct against models of
similar size, including a control in which the Qwen2.5-0.5B base model is
fine-tuned with the same corpus and the same recipe (\S\ref{sec:sft}). The
defects found and fixed during the process are documented, among them the
contamination of the corpus with C/C++ code fragments
(\S\ref{sec:wsd_stable}). Section~\ref{sec:que_es_llm} covers background
concepts and may be skipped.

\section{What Is a Language Model?}
\label{sec:que_es_llm}

A large language model (LLM) is a neural network, typically based on the
Transformer architecture \citep{vaswani2017attention}, trained to predict the
next \emph{token} of a text sequence given the preceding ones. A token is the
model's minimal unit of processing---a word, part of a word, or a character,
depending on the specific vocabulary---and is obtained through a prior
\textbf{tokenization} step: the raw text is segmented into a finite sequence
of these units drawn from a fixed vocabulary (in Alfa 1, 48,000 tokens,
obtained with the BPE algorithm, \emph{Byte-Pair Encoding}). Each token is
then converted into a fixed-dimensional numerical vector by means of an
\textbf{embedding} table learned during training, which constitutes the
internal representation on which the rest of the model operates.

This sequence of vectors passes through a stack of Transformer blocks (18 in
the case of Alfa 1; see \S\ref{sec:arquitectura}), each composed of an
\textbf{attention} mechanism (\emph{self-attention}), which allows each
position in the sequence to weigh the relevant information from the previous
positions, and a \textbf{feed-forward} network that transforms that
information independently at each position. Information about the
\emph{order} of the tokens---lost by construction in the attention
mechanism, which by itself does not distinguish positions---is reintroduced
through a positional encoding; Alfa 1 uses RoPE (\emph{Rotary Position
Embedding}, \S\ref{sec:arquitectura}). After all the blocks, a final linear
projection maps the resulting vector to a probability distribution over the
48,000 tokens of the vocabulary, from which the next generated token is
sampled (or the most likely one is chosen).

Training is organized in successive phases. \textbf{Pretraining} fits the
parameters on a massive volume of unlabeled text through the next-token
prediction task, and is the phase that determines most of the model's
linguistic and factual knowledge. Starting from the pretrained model (the
\emph{base} model), later phases such as \textbf{instruction tuning} (SFT)
and reinforcement learning from human feedback (RLHF) or direct preference
optimization (DPO) can specialize it to follow instructions and hold a
dialogue. This work documents the pretraining of the Alfa 1 base model and
the SFT of Alfa 1 Instruct; it does not include a preference-optimization
stage of its own.

\subsection{Scale, Chinchilla, and Extended Training}
\label{sec:chinchilla_sobreentrenamiento}

The scale of a model cannot be interpreted separately from the number of
tokens it has seen. Scaling laws empirically model the loss as the sum of an
irreducible limit and terms that decrease as the parameters $N$ and the data
$D$ increase. In a simplified form,
\begin{equation}
L(N,D) \simeq E + \frac{A}{N^{\alpha}} + \frac{B}{D^{\beta}},
\end{equation}
with positive exponents. The improvement continues as $N$ or $D$ increases,
but each additional increment reduces the loss less than the previous one:
these are \textbf{diminishing returns}, not a threshold beyond which learning
from more data necessarily stops being useful \citep{hoffmann2022chinchilla}.

Chinchilla answers a precise question: with a \textbf{fixed training
budget}, which combination of size and tokens minimizes the loss? Its
experiments conclude that, as compute increases, parameters and tokens should
grow in approximately equal proportion. The rule of thumb of about 20 tokens
per parameter is often used as a reference for that regime,
although it is not a universal constant: it depends on the data
distribution, the architecture, the optimizer, and the objective being
measured. For 519.7M parameters, that reference would correspond to about
10.4B tokens. The 80B tokens of Alfa 1 amount to approximately \textbf{154
tokens per parameter}, about 7.7 times that reference, so the model is
\textbf{over-trained relative to the Chinchilla compute optimum}.

Here, \emph{over-training} does not automatically mean overfitting or that
the validation loss gets worse. It means that, if the only goal were to
obtain the lowest loss at the end of \emph{a single training run} with the
same compute, the Chinchilla frontier would recommend shifting part of the
budget to a larger model. That criterion changes when the number of
parameters is fixed by the deployment target. A larger model makes every
query more expensive and may no longer fit on the device; training for longer
increases the cost once, but preserves the size, the memory, and the
approximate cost of every subsequent inference. If the model is reused many
times, jointly optimizing training and inference favors smaller models
trained on more tokens \citep{sardana2024beyond}.

Later evidence further shows that validation loss and average downstream task
performance can keep improving far beyond the Chinchilla point, predictably
although with ever smaller marginal gains \citep{gadre2025overtraining}.
SmolLM2 offers a nearby example: its 1.7B model is trained on around 11T
tokens and combines stages with mixtures reinforced with mathematics, code,
and instructions \citep{allal2025smollm2}. The practical interest of extended
training is therefore to obtain more capability within a fixed memory and
latency envelope. It does not remove the representational limits of a small
model, nor does it guarantee that any additional data will help: as the gain
per token shrinks, the quality, deduplication, and composition of the corpus
become more important---a point that Section~\ref{sec:preentrenamiento}
revisits with a concrete case. Alfa 1 adopts this trade-off with a much
smaller budget than those industrial families and evaluates the result
obtained, without claiming that 80B is the specific optimum for its
architecture and its corpus.

\subsection{Model Sizes and Edge Applications}
\label{sec:tamanos_edge}

The number of parameters of an LLM---the set of weights learned during
training---directly conditions its inference cost (the memory and compute
needed to generate text) and, to a large extent, its capability. The largest
models (tens or hundreds of billions of parameters) require specialized
server infrastructure (data-center GPUs with tens of GB of memory) and are in
practice accessible only through a cloud API. In contrast, small language
models (SLMs), typically from hundreds of millions to a few billion
parameters, can run locally on \textbf{edge devices}---laptops without a
dedicated GPU, mobile phones, embedded boards, or even microcontrollers at
the lower end of the range---without depending on connectivity or on
third-party infrastructure.

This ability to run locally matters for several reasons that are independent
of the model's raw performance: \textbf{privacy} (the user's data never
leave the device), \textbf{cost} (no per-token billing and no server
infrastructure), \textbf{latency} (no round trip to a remote server), and
\textbf{offline availability} (operation in environments without internet
access or with network restrictions). These properties make SLMs especially
well suited to educational and vocational-training applications (local
teaching assistants, tools that do not depend on connectivity in classrooms
or workshops), embedded and autonomous systems that must operate offline, and
any context in which sending data to a third party is undesirable or
infeasible. Alfa 1, with \textasciitilde520M parameters, sits in this
segment of the design space, and the chosen scale responds to that constraint
rather than to any consideration of compute optimality. Its weights take up
1.0~GB at 16-bit precision and 554~MB when quantized to 8 bits (GGUF Q8\_0
format, with which it has been deployed in \emph{llama.cpp}/Ollama), a
footprint that fits in the memory of an embedded board such as the Raspberry
Pi 4 or 5 (4--8~GB of RAM) and leaves headroom for the context and the rest
of the system. This report does not include latency measurements on that
type of hardware.

\section{Architecture}
\label{sec:arquitectura}

Alfa 1 uses a Llama/Qwen-style architecture: RoPE (\emph{Rotary Position
Embedding}) for positional encoding, RMSNorm instead of LayerNorm, the SwiGLU
activation in the feed-forward layer, and \emph{grouped-query attention}
(GQA) to reduce the memory cost of the KV cache. The weights of the embedding
matrix are shared with the output layer (\emph{weight tying}).
Table~\ref{tab:arquitectura} lists the hyperparameters.

\begin{table}[H]
\centering
\caption{Architectural hyperparameters of Alfa 1.}
\label{tab:arquitectura}
\begin{tabular}{ll}
\toprule
Hyperparameter & Value \\
\midrule
Total parameters & 519.7M \\
Embedding dimension & 1,536 \\
Number of layers & 18 \\
Attention heads (Q) & 24 \\
KV heads (GQA) & 6 \\
FFN hidden dimension (SwiGLU) & 4,096 \\
Vocabulary & 48,000 (custom BPE) \\
Final context length (\emph{block size}) & 8,192 \\
RoPE frequency base ($\theta$) & 10,000 \\
RMSNorm epsilon & $1\times10^{-5}$ \\
Weight tying & Yes \\
\bottomrule
\end{tabular}
\end{table}

\section{Pretraining}
\label{sec:preentrenamiento}

\begin{figure}[H]
  \centering
  \includegraphics[width=0.96\linewidth]{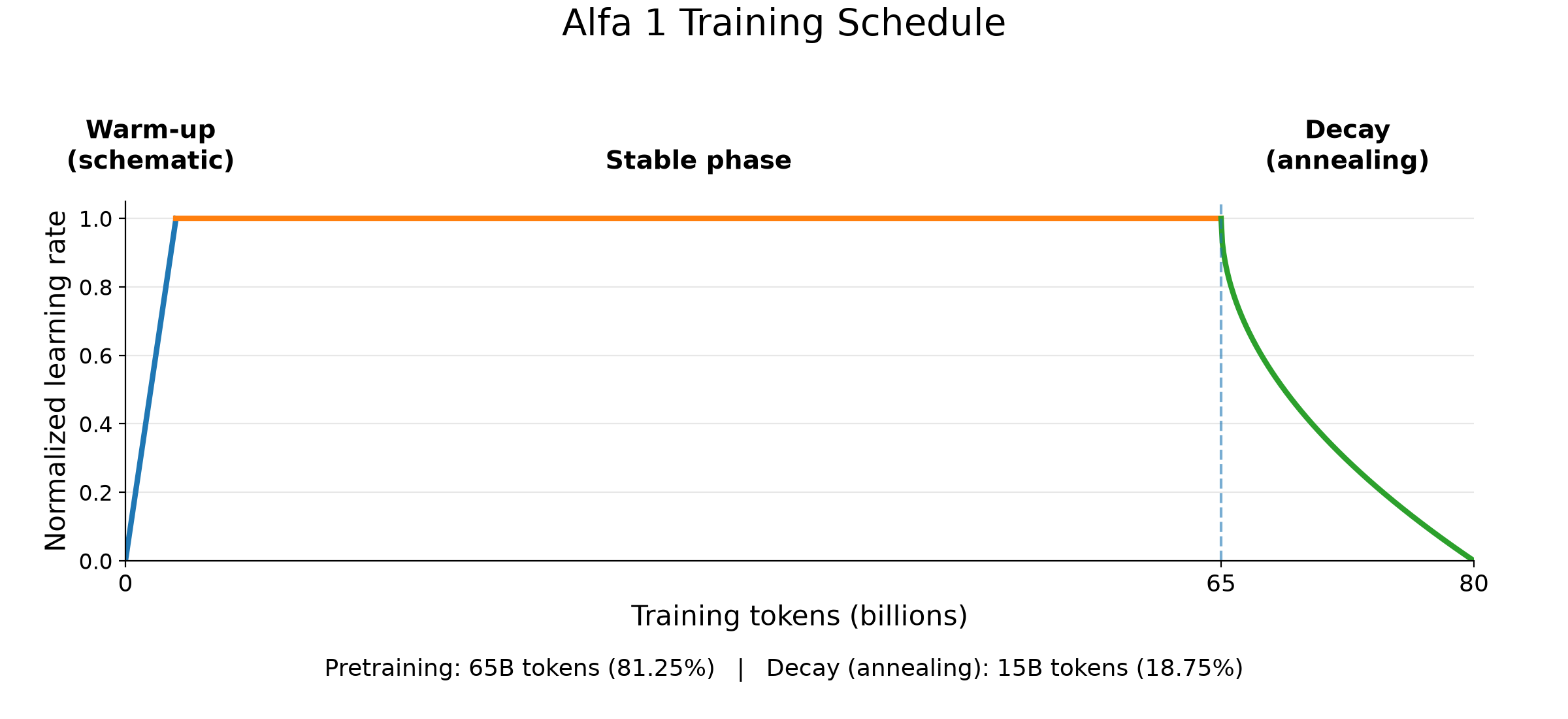}
  \caption{Overall training schedule of Alfa 1. The first 65B tokens
  correspond to the main pretraining, formed by the warmup and the WSD stable
  phase (81.25\% of the total). The final 15B tokens constitute the annealing
  phase (18.75\%), during which the learning rate follows a $1-\sqrt{x}$
  decay and the data mixture is enriched. The duration of the warmup is shown
  schematically and is not drawn to scale in tokens.}
  \label{fig:full_schedule}
\end{figure}

The training of Alfa 1 was designed as a three-phase WSD
(\emph{Warmup-Stable-Decay}) recipe. First, a warmup progressively raises the
learning rate to its target value; then, a stable phase holds that value for
most of pretraining; finally, the decay constitutes a final annealing phase
during which the data mixture also changes. The first two stages form the
main pretraining, with 65B tokens (81.25\% of the total budget of 80B),
whereas the final 15B tokens (18.75\%) correspond entirely to the final
annealing. Figure~\ref{fig:full_schedule} gives an overview of this strategy.

\FloatBarrier

\paragraph{Hardware, duration, and block size.}
Training was carried out on an NVIDIA GeForce RTX 5090 GPU and took a total
of \textbf{25 days and 10 hours}. The block size increased progressively over
the course of training: it started at 1K tokens and reached 8K during
annealing, and the training throughput fell from 40,000 to 29,000 tokens/s
along that progression (Table~\ref{tab:bloques_entrenamiento}).

\begin{table}[H]
\centering
\small
\caption{Block-size progression and training throughput of Alfa 1 on an
RTX 5090.}
\label{tab:bloques_entrenamiento}
\renewcommand{\arraystretch}{1.15}
\begin{tabularx}{\textwidth}{>{\raggedright\arraybackslash}X rrr}
\toprule
\textbf{Training segment} & \textbf{Block} & \textbf{Tokens/block} & \shortstack[r]{\textbf{Throughput}\\\textbf{(tokens/s)}} \\
\midrule
Start to 40\% & 1K & 1,024 & 40,000 \\
From 40\% to 60\% & 2K & 2,048 & 38,000 \\
From 60\% to the start of annealing & 4K & 4,096 & 34,000 \\
Annealing phase & 8K & 8,192 & 29,000 \\
\bottomrule
\end{tabularx}
\end{table}

\paragraph{Progressive context window.}
The gradual increase of the block size has two motivations. The first is
cost: attention grows quadratically with the sequence length, so a short
block speeds up training (40,000 tokens/s with 1K versus 29,000 with 8K in
Table~\ref{tab:bloques_entrenamiento}) and also reduces gradient variance in
the first iterations, which allows more stable training
\citep{li2022seqlenwarmup}. The second is that a long window contributes
little at the beginning: the model first learns local regularities---lexicon,
morphology, syntax---and only later is in a position to exploit dependencies
thousands of tokens apart, so it is not worth paying the cost of a wide
context while the model cannot take advantage of it. A longer final context
makes it possible to process complete documents, conversations, and programs
without truncating them. This is standard practice in the reference
families: Qwen2.5 pretrains with 4K and extends to 32K in the last phase
\citep{yang2024qwen25}; Llama 3 pretrains with 8K and extends in stages up to
128K only at the end, because of the quadratic cost of attention
\citep{dubey2024llama3}; and continued pretraining from a short-context
checkpoint is as effective as training with long sequences from the start,
with much less compute \citep{xiong2023longcontext}. In Alfa 1 the extension
is done within pretraining itself, so that the annealing phase already runs
with the final 8K context.

\subsection{Training Corpus and Filtering Process}
\label{sec:corpus_filtrado}

\begin{figure}[H]
  \centering
  \includegraphics[width=0.98\linewidth]{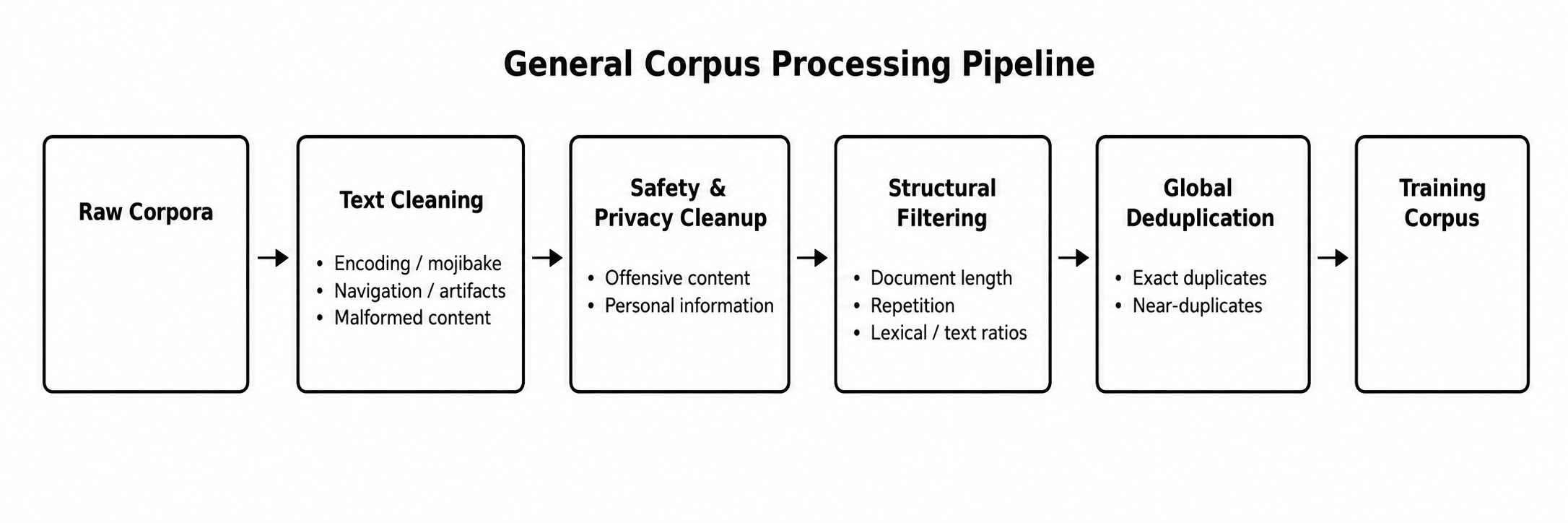}
  \caption{Common cleaning and quality-control process for the corpus: text
  cleaning, safety and privacy, structural filtering, and global
  deduplication.}
  \label{fig:pipeline_corpus}
\end{figure}

The corpus of Alfa 1 is \textbf{bilingual with a larger weight on Spanish}:
42\% Spanish, 40\% English, and 18\% code, in line with the linguistic goal
of the model (\S\ref{sec:introduccion}). The sources are organized into five
broad data types: general web, narrative, knowledge, mathematical reasoning,
and code. Table~\ref{tab:fuentes_corpus} gives a generic summary of the
source families and the type of content used in each category. The initial
selection of each source is made according to its own characteristics; once
the data have been acquired, the material added to the corpus goes through a
common cleaning and quality-control process (Figure~\ref{fig:pipeline_corpus}).

\begin{table}[H]
\centering
\small
\caption{Data types and source families of the Alfa 1 pretraining corpus.}
\label{tab:fuentes_corpus}
\renewcommand{\arraystretch}{1.18}
\begin{tabularx}{\textwidth}{>{\raggedright\arraybackslash}p{0.20\textwidth} >{\raggedright\arraybackslash}X}
\toprule
\textbf{Data type} & \textbf{Source families and content} \\
\midrule
General web & Text from general-purpose web crawling, with diversity of topics and linguistic registers. \\
Narrative & Books in the public domain or under compatible licenses, dialogue corpora, articles and narrative texts from the web, together with synthetically generated stories. \\
Knowledge & Encyclopedic, scientific, and academic sources; educational web content subjected to stringent filtering; and synthetic data derived from structured or document-based knowledge sources. \\
Mathematical reasoning & Specialized mathematics corpora, collections of problems and solutions, and synthetic data oriented towards reasoning and step-by-step problem solving. \\
Code & Public software repositories and structured data, covering several programming languages and markup or data-interchange formats. \\
\bottomrule
\end{tabularx}
\end{table}

\FloatBarrier

This process consists of four main stages. First, \textbf{text cleaning} is
performed to fix encoding problems and \emph{mojibake}, strip navigation
elements and other artifacts, and remove malformed content. Next comes a
\textbf{safety and privacy} stage, aimed at removing offensive terms and
personally identifiable information. A \textbf{structural filtering} step
then follows, based on properties such as document length, excessive
repetition, and various lexical or textual ratios. Finally, \textbf{global
deduplication} is applied across the whole set of sources to remove both
exact duplicates and near-duplicates. This last stage is performed globally,
rather than separately for each source, in order to also detect overlaps
between corpora of different provenance.

\FloatBarrier

\subsection{Warmup Phase}
\label{sec:warmup}

Training begins with a gradual increase of the learning rate from a very low
value up to the target value. This warmup avoids applying, from the very
first updates, the step size used during the stable regime. The use of
warmup has been established practice since the first Transformers
\citep{vaswani2017attention}; later analyses show that its usefulness is not
merely heuristic. In systematic experiments with SGD and Adam,
\citet{kalra2024warmup} find that warmup makes it possible to tolerate larger
target learning rates by driving the optimization towards better-conditioned
regions of the loss landscape, which also makes hyperparameter selection more
robust.

In Alfa 1 this stage serves strictly to stabilize the optimization: the
general pretraining mixture is still used, and the domain bias reserved for
the final annealing phase is not yet introduced.

\subsection{Stable Phase of the WSD Schedule}
\label{sec:wsd_stable}

For most of the main pretraining, Alfa 1 keeps the learning rate
approximately constant, following the WSD philosophy introduced by MiniCPM to
facilitate continuous training and domain adaptation \citep{hu2024minicpm}.
Unlike a cosine schedule defined end to end, a long stable phase does not
require fixing the training duration in advance: at the end of the stable
phase, a full copy of the model and optimizer state is kept \emph{before}
annealing starts, and that checkpoint acts as a reusable base branch from
which a future version can continue with additional tokens, try a different
annealing mixture, or work with a different compute budget, without
repeating the 65B tokens already consumed. \citet{hagele2024scaling} describe
the checkpoints before the cooldown as the natural point from which to
continue with a high learning rate, and show that the decay can be started
retrospectively from one of them; \citet{wen2024wsd} analogously formulate a
stable ``main branch'' from which decay branches can be opened for different
budgets.

The interpretation proposed by \citet{wen2024wsd} helps to explain why an
apparently higher loss during the stable phase does not imply a lack of
progress. In their ``river valley'' loss-landscape model, a high learning
rate sustains transverse oscillations but allows fast progress along the
main direction of the valley; the final drop of the learning rate reduces
those oscillations and reveals part of the accumulated progress. This
separation between stable exploration and a final cooldown is the property
that Alfa 1 exploits.

The data mixture of this phase is the general one described in
\S\ref{sec:corpus_filtrado} (42\% Spanish, 40\% English, and 18\% code, the
latter counted as a group separate from the two languages); the domain
breakdown of the enriched annealing mixture is given in
Table~\ref{tab:corpus_final}.

During this phase, a domain-contamination defect was also detected:
recurring fragments of C/C++/React code appeared in unrelated generations.
Analysis of the corpus showed that the source was short, extremely repeated
headers within the code subset, a pattern consistent with the memorization
risks documented by \citet{lee2022deduplicating}. The fix combines
near-duplicate deduplication by normalized prefix with a deliberate
reduction of the weight of code in the stable mixture, reserving its
reinforcement for the final phase, by then deduplicated.

\subsection{Final Annealing and Enrichment of the Data Mixture}
\label{sec:final_annealing}

After the 65B tokens of main pretraining, Alfa 1 enters a final annealing
phase of 15B tokens. During this stage, the learning rate is progressively
reduced following a $1-\sqrt{x}$ function until it reaches its minimum value.
In parallel, the composition of the corpus is modified, deliberately
over-representing higher-quality data and domains of particular value for the
model's goal, mainly \textbf{code}, \textbf{mathematical reasoning}, and
\textbf{general knowledge}.

Enriching the mixture and lowering the learning rate are distinct decisions,
although in Alfa 1 they are applied during the same final phase. Qwen2
highlights the importance of selecting high-quality data and of optimizing
the pretraining mixture, with special attention to domains such as code and
mathematics \citep{yang2024qwen2}. Llama 3 provides a particularly direct
precedent for combining both mechanisms in the final phase: during its
annealing it also modifies the data distribution to increase the weight of
high-quality sources and selected domains \citep{dubey2024llama3}.
ModernBERT adopts a strategy close to the one used here: after a
constant-learning-rate phase, it upsamples higher-quality sources and applies
a $1-\sqrt{x}$ decay; its authors further report that this form of decay
outperformed the linear and cosine alternatives in their ablations
\citep{warner2024modernbert}. Alfa 1 additionally keeps a minority fraction
of general data to preserve domain breadth.

\begin{figure}[H]
  \centering
  \includegraphics[width=0.72\linewidth]{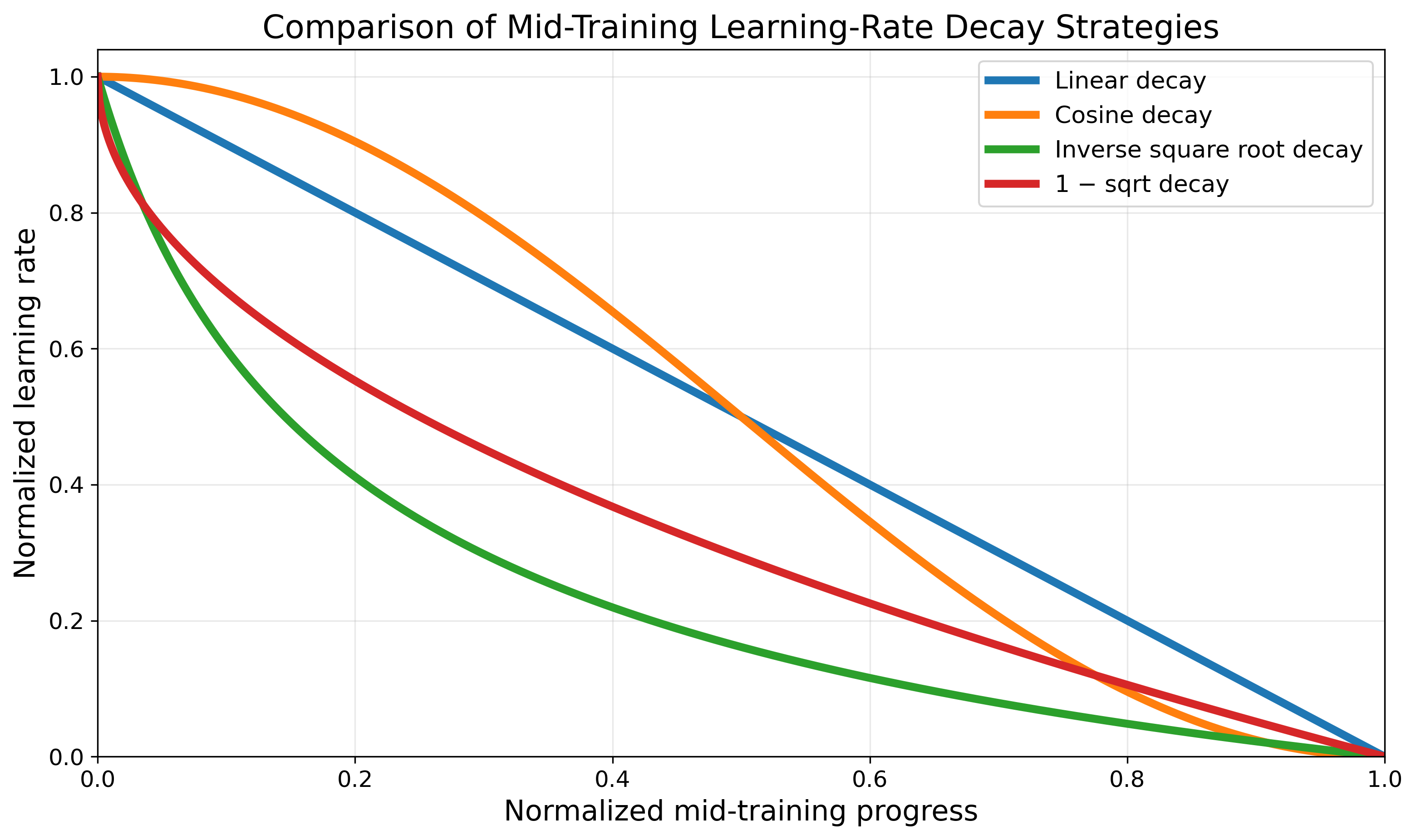}
  \caption{Normalized comparison of several learning-rate decay strategies:
  linear, cosine, inverse square root, and $1-\sqrt{x}$. Alfa 1 adopts
  $1-\sqrt{x}$ over the full 15B tokens of final annealing. The inverse
  square-root curve is rescaled in the figure solely so that it shares the
  same visual endpoints.}
  \label{fig:decay_comparison}
\end{figure}

The shape of the decay is not a purely cosmetic detail.
Figure~\ref{fig:decay_comparison} compares linear, cosine, inverse
square-root, and $1-\sqrt{x}$ decay. \citet{hagele2024scaling} show that
keeping a constant learning rate and adding a short cooldown can reach a
final loss comparable to that of a well-tuned cosine schedule. In their
ablations, $1-\sqrt{x}$ consistently outperforms linear decay; moreover, the
benefit of lengthening the cooldown plateaus at around 20\% of the steps, and
the authors observe that a 10--20\% cooldown is already competitive with
cosine. The final 15B tokens of Alfa 1 represent 18.75\% of the full
training run, so the chosen length falls within that experimental regime.
This agreement constitutes a design justification, not a demonstration of
optimality specific to Alfa 1, which will have to be checked through
dedicated ablations.

Code, arithmetic, and knowledge together account for 72.5\% of the tokens of
the final annealing, compared with a more generalist mixture in the stable
phase (Table~\ref{tab:corpus_final}).

\begin{table}[H]
\centering
\small
\caption{Domain composition of the 15B tokens of final annealing.
\emph{Literature} and \emph{Dialogues} are an approximate breakdown of the
``rest'' block; the remaining values are design targets.}
\label{tab:corpus_final}
\begin{tabular}{lc}
\toprule
Domain (sources) & \% of the final phase \\
\midrule
Code (Python, C/C++, Shell, JS, JSON) & 27.50\% \\
Arithmetic (EN/Aritmetica, ES/aritmetica) & 25.00\% \\
Literature (ES/Literatura, synthetically generated stories) & \textasciitilde0.3\% \\
Dialogues (EN/Dialogos, ES/Dialogos) & \textasciitilde3.5\% \\
Knowledge (EN/wikipedia, ES/Wikipedia) & 20.00\% \\
Rest (CulturaX ES/EN, ALIA-legal, NOTICIAS\_WARC, & \\
\quad Pleias\_Wiki\_sinte/sintetico, STEM, Red\_Pajama) & \textasciitilde23.7\% \\
\bottomrule
\end{tabular}
\end{table}

\FloatBarrier

\section{Evaluation of the Base Model}
\label{sec:bancos_evaluacion}

The base model is evaluated by likelihood, comparing the probability it
assigns to several continuations, since it does not follow instructions.
Alongside the usual public benchmarks (Table~\ref{tab:pruebas_evaluacion}) we
use BCC-ES (\S\ref{sec:bcc_es}), an in-house Spanish benchmark. The
benchmarks for the instruction-tuned model are described in
\S\ref{sec:bancos_sft}.

\subsection{BCC-ES: Banco de Conocimiento y Competencias en Español}
\label{sec:bcc_es}

BCC-ES (\emph{Banco de Conocimiento y Competencias en Español}, ``Spanish
Knowledge and Skills Benchmark'') is an in-house forced-choice benchmark:
each item is evaluated by likelihood (we check which option the model assigns
the highest log-probability to as a continuation of the prompt), so it works
the same way on a pretraining checkpoint as on an instruction-tuned one. It
is divided into two blocks with different chance levels, so their raw
percentages are not comparable with each other:

\begin{itemize}
  \item \textbf{Knowledge} (\emph{Conocimiento}; column ``knowl.'' in the
  results tables): 1,279 multiple-choice questions with 4 options (chance
  25\%), spread over general-knowledge and domain-specific
  categories---geography, history, science, language and literature,
  mathematics, technology and electronics, art and music, general knowledge,
  philosophy, computer science, sports, economics and society, and physics
  and chemistry (the latter, 170 items at the level of the first year of
  \emph{Bachillerato}, the Spanish upper-secondary stage, with distractors
  generated programmatically by perturbing the numerical result, starting
  from a question bank with hand-verified solutions).
  \item \textbf{Skills} (\emph{Competencias}; column ``skills''): 970
  forced-choice items between two continuations, one correct and one
  incorrect (chance 50\%), spread over 9 categories---entity tracking,
  reasoning, code, common sense, reading comprehension, grammatical
  agreement, coreference, causality, and mathematical calculation---designed
  to measure capabilities of the base model that are independent of raw
  factual knowledge.
\end{itemize}

The benchmark was revised after an earlier version was found to contain
duplicate questions, a knowledge category (mathematics) that measured
memorization of specific arithmetic results rather than conceptual knowledge,
and a skills category (causality) whose distractors could be guessed without
reading the prompt. The results of Alfa 1 and Qwen1.5-0.5B use the corrected
benchmark.

\subsection{Base Model Results}
\label{sec:resultados}

\paragraph{What each benchmark measures.}
The evaluation combines four public reference benchmarks with BCC-ES,
developed for this work. Table~\ref{tab:pruebas_evaluacion} explains the
capabilities they evaluate and their formats, and lists the original
publications. MMLU, GSM8K, and HellaSwag were proposed in English; HumanEval
evaluates programming in Python. BCC-ES complements those benchmarks with a
specific evaluation of knowledge and skills in Spanish, consistent with the
linguistic goal of Alfa 1. None of the benchmarks, taken separately,
constitutes a complete measure of model quality, and their percentages do not
represent a common scale of difficulty.

\begin{table}[H]
\centering
\small
\caption{Benchmarks used in the comparison: capability evaluated, format,
and original reference. The formats described are those of each benchmark;
the scope of the runs in this report is indicated in the text.}
\label{tab:pruebas_evaluacion}
\renewcommand{\arraystretch}{1.15}
\begin{tabularx}{\textwidth}{>{\raggedright\arraybackslash}p{0.24\textwidth} >{\raggedright\arraybackslash}X >{\raggedright\arraybackslash}p{0.32\textwidth}}
\toprule
\textbf{Benchmark and reference} & \textbf{What it measures} & \textbf{Evaluation format} \\
\midrule
\textbf{MMLU}\newline\citep{hendrycks2021mmlu} & Knowledge and problem solving in 57 academic and professional subjects, such as history, science, law, and computer science. & Four-option questions; percentage of correct answers. Chance: 25\%. \\
\addlinespace
\textbf{GSM8K}\newline\citep{cobbe2021gsm8k} & Solving grade-school math problems stated in natural language that require chaining several steps. & Generation of a solution and checking of the final numerical answer against the reference. \\
\addlinespace
\textbf{HumanEval}\newline\citep{chen2021humaneval} & Functional correctness of programs: generating a Python function from its signature and description. & Execution of unit tests. The original protocol uses \emph{pass@$k$}: success of at least one of $k$ solutions generated per problem. \\
\addlinespace
\textbf{HellaSwag}\newline\citep{zellers2019hellaswag} & Common sense about everyday situations and activities, by identifying a plausible continuation of a context. & Selection among four continuations, with distractors obtained through adversarial filtering. Chance: 25\%. \\
\addlinespace
\textbf{BCC-ES}\newline This work, \S\ref{sec:bcc_es} & Knowledge and skills in Spanish, including reading comprehension, agreement, coreference, reasoning, and code. & Likelihood-based choice: 1,279 knowledge questions with four options and 970 skills items with two. Chance: 25\% and 50\%, respectively. \\
\bottomrule
\end{tabularx}
\end{table}

MMLU is evaluated in the 5-shot setting, with five solved examples included
in the context. HellaSwag uses a subset of 200 validation examples, scored by
likelihood. The values for Alfa 1 correspond to the checkpoint selected at
the end of annealing.

\begin{table}[H]
\centering
\small
\caption{Training budget of Alfa 1 versus reference models of comparable
size: parameters and tokens seen during pretraining
\citep{biderman2023pythia,qwen2024qwen15,allal2025smollm2,gonzalez2025salamandra,yang2024qwen25,qwen2025qwen3}.
When the source does not publish an exact token count, the figure is marked
as estimated.}
\label{tab:parametros_tokens}
\begin{tabular}{lrrr}
\toprule
Model & Parameters & Training tokens & $\times$ vs.\ Alfa 1 \\
\midrule
\textbf{Alfa 1} & \textbf{520M} & \textbf{80B} & \textbf{1$\times$} \\
Pythia-410m      & 410M & 300B    & 3.8$\times$ \\
Qwen1.5-0.5B     & 500M & 3T      & 37.5$\times$ \\
SmolLM2-360M     & 360M & 4T      & 50$\times$ \\
Salamandra-2B    & 2B   & 12.875T & 161$\times$ \\
Qwen2.5-0.5B     & 500M & 18T     & 225$\times$ \\
Qwen3-0.6B       & 600M & 36T     & 450$\times$ \\
\bottomrule
\end{tabular}
\end{table}

\begin{table}[H]
\centering
\small
\caption{Results of Alfa 1 and the reference models on the benchmarks
described in Table~\ref{tab:pruebas_evaluacion}.}
\label{tab:resultados}
\begin{tabular}{lcccccc}
\toprule
Model & MMLU & GSM8K & HumanEval & HellaSwag & \multicolumn{2}{c}{BCC-ES} \\
       &      &       &           &           & knowl. & skills \\
\midrule
\textbf{Alfa 1} & 30.9\% & 5.4\%  & 5.5\%  & 34.0\% & 48\% & 66\% \\
Qwen1.5-0.5B    & 31.4\% & 17.9\% & 12.2\% & 48.0\% & 42\% & 65\% \\
Qwen2.5-0.5B    & 35.3\% & 36.3\% & 28.7\% & 49.5\% & 48\% & 69\% \\
Qwen3-0.6B      & 35.2\% & 39.1\% & 20.7\% & 46.5\% & 50\% & 69\% \\
Pythia-410m     & 29.5\% & 1.9\%  & 1.2\%  & 39.5\% & 35\% & 58\% \\
SmolLM2-360M    & 36.9\% & 5.0\%  & 0.0\%  & 53.5\% & 38\% & 59\% \\
Salamandra-2B   & 36.7\% & 3.6\%  & 1.8\%  & 60.0\% & 65\% & 70\% \\
\bottomrule
\end{tabular}
\end{table}

\subsection{LLM-Judge Score}
\label{sec:nota_juez}

This complementary evaluation measures the quality of free-form
continuations: each model continues the same 30 prompts in Spanish, 30 in
English, and 15 of Python code, with sampling (temperature 0.8, top\_k 40,
not greedy) to avoid penalizing the models for the repetition loops
characteristic of greedy decoding at this scale. An \emph{LLM judge} scores
each continuation from 1 to 10 for fluency, coherence, and absence of
degeneration, and the scores are averaged per model and language.

\begin{table}[H]
\centering
\small
\caption{LLM-judge score (1--10, mean over 30 continuations in Spanish, 30 in
English, and 15 of Python code, with sampling). The highest score in each
column is shown in bold.}
\label{tab:juez_llm}
\begin{tabular}{lccc}
\toprule
Model & Spanish & English & Code (Python) \\
\midrule
\textbf{Alfa 1} & 6 & 6 & 3 \\
Qwen1.5-0.5B    & 3 & 6 & 4 \\
Qwen2.5-0.5B    & 5 & 6 & \textbf{7} \\
Qwen3-0.6B      & 3 & 4 & \textbf{7} \\
Pythia-410m     & 4 & \textbf{7} & 2 \\
SmolLM2-360M    & 2 & \textbf{7} & 5 \\
Salamandra-2B   & \textbf{7} & \textbf{7} & 2 \\
\bottomrule
\end{tabular}
\end{table}

Several qualitative observations emerge from reading the evaluated
continuations. \textbf{Alfa 1 obtains the highest score in Spanish among the
models of its scale} (in English it ties with Qwen1.5-0.5B and Qwen2.5-0.5B,
all three below Pythia-410m, SmolLM2-360M, and Salamandra-2B), despite having
been trained on a fraction of the data of Qwen1.5, Qwen2.5, and Qwen3; its
Spanish prose, although limited in factual knowledge, largely avoids
repetition loops and maintains reasonable grammar under sampling.
\textbf{Qwen3-0.6B} obtains a low score in Spanish (3) and the lowest score
in English (4) for a systematic reason: in 16 of the 30 Spanish prompts and
in 15 of the 30 English ones, the model reinterprets the narrative as an exam
question and responds in a multiple-choice format (A/B/C/D) followed by a
justification, without ever continuing the requested story; its output is
coherent and well written, but it does not perform the task. The behavior is
not uniform: separating the clearly narrative prompts (``Nunca había visto un
lugar tan silencioso como\ldots'', i.e., ``I had never seen a place as silent
as\ldots'') from the expository ones, Qwen3-0.6B is the \emph{only} model in
the comparison that also turns the narrative ones into exam questions (5 of
10 in Spanish), and the only one that emits assistant-style reasoning traces
(``\emph{Okay, let me try to figure this out}'') despite being a base
checkpoint; the other models, including Alfa 1, never do so on a narrative
prompt in Spanish. This observation describes the continuations in this
sample and does not allow any inference about the composition of its corpus
or about contamination from the evaluation benchmarks.

By contrast, \textbf{Qwen2.5-0.5B and Qwen3-0.6B clearly dominate the code
block} (7/10 each), correctly solving functions such as \texttt{es\_par},
\texttt{factorial}, or \texttt{buscar\_elemento} with a success rate far
higher than that of the rest; Alfa 1, Pythia-410m, and Salamandra-2B often
produce code that is syntactically plausible but logically incorrect,
consistent with their low HumanEval figures (Table~\ref{tab:resultados}).
The most pronounced finding is \textbf{language confusion towards English in
SmolLM2-360M}: 18 of its 30 Spanish continuations are written partly or
entirely in English (e.g., blocks of blog comments, cookie-notice text, or
narrative dialogue entirely in English in response to a Spanish prompt),
which explains its lowest score in Spanish (2/10) despite being, together
with Pythia-410m and Salamandra-2B, one of the models with the best English
prose (7/10); a milder pattern of the same phenomenon---inserting Chinese
characters or words in the middle of a response in Spanish or
English---appears occasionally in Qwen1.5-0.5B and Qwen2.5-0.5B. This is
consistent with the hypothesis that a model without a substantial presence of
Spanish (or, in the case of SmolLM2, with a pretraining mixture focused
almost entirely on English) is at greater risk of drifting towards its
dominant language when generating with non-deterministic decoding, although
with a sample of 30 prompts per model this observation is no substitute for
an experiment specifically designed to measure it.

\section{Instruction Tuning: Alfa 1 Instruct}
\label{sec:sft}

Starting from the final annealing checkpoint (\S\ref{sec:final_annealing}),
\textbf{Alfa 1 Instruct} is trained by instruction tuning (\emph{supervised
fine-tuning}, SFT).

\subsection{Fine-Tuning Procedure}
\label{sec:sft_procedimiento}

SFT is performed as full fine-tuning (without LoRA adapters) over all the
parameters of the annealing checkpoint. Each example is serialized with the
\texttt{<USER>}, \texttt{<ASSISTANT>}, and \texttt{<FIN>} markers, and the
loss function is masked so that it is computed only on the
\texttt{<ASSISTANT>...<FIN>} span, so the model is not penalized for
predicting the user turn. The eleven special tokens of the format are
already defined in the pretraining tokenizer, so fine-tuning does not extend
the vocabulary or the embedding table; the base model uses
\texttt{<|endofstory|>} as the document separator, and \texttt{<FIN>} acts as
the \emph{EOS} token of the instruction-tuned model. Fine-tuning runs for two
epochs with a learning rate that decreases from $2\times10^{-5}$ to
$2\times10^{-6}$ and an effective batch size of 48
(Table~\ref{tab:sft_hparams}).

\begin{table}[H]
\centering
\caption{Instruction-tuning hyperparameters of Alfa 1.}
\label{tab:sft_hparams}
\begin{tabular}{ll}
\toprule
Hyperparameter & Value \\
\midrule
Method & Full fine-tuning (no LoRA) \\
Effective batch size & 48 \\
Epochs & 2 \\
Learning rate & $2\times10^{-5} \rightarrow 2\times10^{-6}$ (cosine) \\
Warmup steps & 100 \\
Precision & bfloat16 \\
Loss mask & \texttt{<ASSISTANT>...<FIN>} span only \\
\bottomrule
\end{tabular}
\end{table}

The learning rate, much more conservative than that of pretraining, and the
two epochs without early stopping are deliberate: the model starts from
extensive pretraining, and the goal of SFT is to teach the format and the
conversational behavior without degrading the acquired knowledge. The cosine
decay is computed so as to reach its minimum at the end of the second epoch,
so the number of steps depends on the size of the corpus. The same corpus and
the same hyperparameters are applied to the Qwen2.5-0.5B base model
\citep{yang2024qwen25} as a \textbf{control} (\S\ref{sec:sft_comparacion});
the control holds the recipe fixed, although it does not separately isolate
architecture, tokenizer, and pretraining, which all change at once when the
starting model is replaced.

\subsection{Instruction Corpus}
\label{sec:sft_corpus}

The fine-tuning corpus comprises \textbf{110,061 bilingual examples} (53,307
in Spanish, 56,754 in English), organized by the behavior that each block
teaches rather than by provenance. Its foundation is Alpaca
\citep{taori2023alpaca}, translated in full into Spanish to provide
equivalent general coverage in both languages, on top of which two types of
material are added: public datasets that cover capabilities absent from
Alpaca---verifiable format constraints and rewriting of a given text, taken
from SmolTalk \citep{allal2025smollm2}, and human dialogue in Spanish from
OpenAssistant \citep{kopf2023oasst}---and in-house generators written for
specific coverage gaps, each verified programmatically before inclusion (that
the JSON validates, that the calculation is correct, that the requested
constraint is satisfied in the reference response).
Table~\ref{tab:sft_bloques} shows the resulting composition.

The multiple-choice and constrained-response block (0.4\%) is the only one
that teaches the model to return a letter or an exact set phrase with no
additional text. Section~\ref{sec:sft_comparacion} shows that the added
behaviors are learned unevenly.

\begin{table}[H]
\centering
\small
\caption{Composition of the instruction corpus by behavior taught.
Percentages over 110,061 examples.}
\label{tab:sft_bloques}
\renewcommand{\arraystretch}{1.12}
\begin{tabularx}{\textwidth}{>{\raggedright\arraybackslash}X r r}
\toprule
\textbf{Block} & \textbf{Examples} & \textbf{\%} \\
\midrule
General instruction (translated Alpaca, ES/EN) & 61,657 & 56.0 \\
Verifiable format constraints & 9,923 & 9.0 \\
Task on a given text: rewriting, summarizing, titling & 9,224 & 8.4 \\
Multi-turn dialogue and topic coherence & 6,845 & 6.2 \\
Mathematics and step-by-step reasoning & 4,900 & 4.5 \\
Human dialogue in Spanish & 4,605 & 4.2 \\
Programming & 3,355 & 3.0 \\
Coverage of under-represented domains & 3,027 & 2.8 \\
Identity, safety boundaries, and response to criticism & 1,848 & 1.7 \\
Structured output (JSON) & 1,507 & 1.4 \\
Professional writing (email, procedure) & 1,437 & 1.3 \\
ReAct agent (reasoning and tool use) & 1,121 & 1.0 \\
Multiple choice and constrained response & 400 & 0.4 \\
ES$\leftrightarrow$EN translation & 212 & 0.2 \\
\midrule
\textbf{Total} & \textbf{110,061} & \textbf{100.0} \\
\bottomrule
\end{tabularx}
\end{table}

The corpus is split into 102,055 training examples and 8,006 validation
examples, with the split determined by the canonical content of each example
and checked a posteriori: \textbf{zero overlap} between the two splits. This
check is necessary when the corpus contains families generated from the same
template: if variants of the same case fall into both splits, the validation
loss no longer measures generalization.

\FloatBarrier

\subsection{Evaluation Benchmarks for the Instruction-Tuned Model}
\label{sec:bancos_sft}

The benchmarks of Section~\ref{sec:bancos_evaluacion} do not check whether a
generated response complies with what is asked. Alfa 1 Instruct is evaluated
on three public benchmarks that measure different aspects.

\paragraph{IFEval-es: following verifiable instructions.}
IFEval \citep{zhou2023ifeval} builds requests whose compliance can be checked
by a program---``write at least 300 words'', ``do not use any commas'',
``answer in JSON format''---so that the evaluation does not depend on any
judge. We use its Spanish version from the IberoBench project
\citep{baucells2025iberobench} (541 prompts, 834 instructions), with two
levels of aggregation: prompt-level (all the constraints of the prompt are
satisfied) and instruction-level (fraction of constraints satisfied). Each
constraint corresponds to a specific behavior in the fine-tuning corpus.

\paragraph{MT-Bench: generation quality and multi-turn dialogue.}
MT-Bench \citep{zheng2023judging} poses 80 open-ended two-turn conversations
in eight categories (writing, roleplay, reasoning, math, coding, extraction,
STEM, and humanities) and scores them from 1 to 10 with an LLM judge. It
measures the quality of the response and the use of the first-turn context,
which IFEval does not cover. We use the 80 original conversations in English
and a Spanish translation, and the judge is a local model, which limits the
comparability of the scores (\S\ref{sec:sft_comparacion}).

\paragraph{Spanish Bench: capability in Spanish.}
The third block, run with \texttt{lm-evaluation-harness}
\citep{gao2024lmeval}, measures comprehension and knowledge in Spanish by
log-likelihood, without generating free-form text: reading comprehension
with belebele \citep{bandarkar2024belebele}, grade-school science questions
with arc\_es \citep{clark2018arc}, natural language inference with xnli\_es
\citep{conneau2018xnli}, and paraphrase identification with paws\_es
\citep{yang2019pawsx}. These tasks depend little on instruction tuning and
mainly measure the capability acquired in pretraining; the control in
\S\ref{sec:sft_comparacion}, where belebele barely moves when the corpus is
changed, is consistent with this.

\subsection{Comparison with Models of Similar Size}
\label{sec:sft_comparacion}

Alfa 1 Instruct is compared with four instruction-tuned models of the same
scale---SmolLM2-360M-Instruct \citep{allal2025smollm2}, Pythia-410m
\citep{biderman2023pythia} fine-tuned with the Tulu~v2 mixture
\citep{ivison2023tulu2}, Qwen2.5-0.5B-Instruct \citep{yang2024qwen25}, and
Qwen3-0.6B \citep{qwen2025qwen3}---on the three benchmarks of
Section~\ref{sec:bancos_sft}. These four are among the models that serve as
references for the base model in Section~\ref{sec:resultados}, here in their
instruction-tuned variants; Pythia has no official variant, so a third-party
fine-tune of the base model is used. A \textbf{control} is added: the
Qwen2.5-0.5B \emph{base} model fine-tuned with the corpus and
hyperparameters of Alfa 1 Instruct, in which only the starting model changes.
The references correspond to the model generations evaluated in this work;
Qwen3.5-0.8B \citep{qwen2026qwen35}, released in February 2026, has not been
evaluated.

The 1B models are left out of the comparison because of their size. Measured
with the same protocol, Llama-3.2-1B-Instruct \citep{meta2024llama32} obtains
a prompt-level score of 0.329 on IFEval-es and 47.1 on belebele, and
gemma-3-1b-it \citep{gemmateam2025gemma3} obtains 0.460 and 36.9.

\begin{table}[H]
\centering
\footnotesize
\caption{Alfa 1 Instruct versus instruction-tuned models of similar size on
the three benchmarks. IFEval-es as accuracy expressed as a fraction
(prompt-level and instruction-level, strict criterion); MT-Bench on a 1--10
scale with a local judge; Spanish Bench in \%. The control row is the
Qwen2.5-0.5B base model fine-tuned with the corpus of this work; the
Pythia-410m row is a third-party fine-tune with the Tulu~v2 mixture.}
\label{tab:sft_tres_bancos}
\renewcommand{\arraystretch}{1.2}
\setlength{\tabcolsep}{4pt}
\begin{tabular}{@{}l c c c r r r r@{}}
\toprule
& & \textbf{IFEval-es} & \textbf{MT-Bench} & & & & \\
\textbf{Model} & \textbf{Params} & \textbf{prompt / inst} &
\textbf{ES / EN} & \textbf{beleb.} & \textbf{arc} & \textbf{xnli} &
\textbf{paws} \\
\midrule
\textbf{Alfa 1 Instruct} & 520M & 0.202 / 0.326 & 1.66 / 1.68 &
27.3 & 25.2 & 42.7 & 46.8 \\
\textit{Control: Qwen2.5-0.5B + our corpus} & 500M & 0.233 / 0.362 &
1.91 / 3.06 & 39.9 & 23.3 & 43.0 & 50.0 \\
\addlinespace
SmolLM2-360M-Instruct & 360M & 0.227 / 0.359 & 1.10 / 3.01 &
23.7 & 22.3 & 35.3 & 56.4 \\
Pythia-410m + Tulu~v2 & 410M & 0.118 / 0.217 & 1.12 / 1.76 &
22.7 & 21.0 & 37.2 & 53.1 \\
Qwen2.5-0.5B-Instruct & 500M & 0.251 / 0.361 & 1.88 / 3.47 &
40.4 & 24.4 & 40.0 & 55.3 \\
Qwen3-0.6B & 600M & 0.519 / 0.628 & 2.81 / 4.47 &
50.4 & 27.1 & 39.5 & 61.0 \\
\addlinespace
\textit{Chance} & --- & --- & --- &
\textit{25.0} & \textit{25.0} & \textit{33.3} & \textit{50.0} \\
\bottomrule
\end{tabular}
\end{table}

\FloatBarrier

\paragraph{Differences by benchmark.}
In \textbf{instruction following}, the prompt-level standard error is
$\pm$0.017 with $n=541$. Alfa 1 Instruct (0.202) is not distinguishable from
SmolLM2-360M-Instruct (0.227) or from Qwen2.5-0.5B-Instruct (0.251): the
differences are 1.0 and 1.9 standard errors. It is above Pythia-410m with
Tulu~v2 (0.118, 3.8 standard errors) and far below Qwen3-0.6B (0.519).

In \textbf{reading comprehension} the ordering changes. SmolLM2-360M-Instruct
(23.7) and Pythia-410m (22.7) are not separated from chance on belebele, and
neither is Alfa 1 Instruct with 27.3 (1.6 standard errors); the two models of
the Qwen family are, with 40.4 and 50.4. On arc\_es no model exceeds chance,
and SmolLM2-360M-Instruct and Pythia-410m fall below it (2.1 and 3.1 standard
errors). On xnli\_es Alfa 1 Instruct obtains 42.7, the highest figure in the
table after the control. On paws\_es it is the only model below chance (46.8
versus 50.0, two standard errors).

On \textbf{MT-Bench}, the scores of all models at this scale are low in
absolute terms, with the difference concentrated in English. In Spanish, Alfa 1
Instruct (1.66) is above SmolLM2-360M-Instruct (1.10) and Pythia-410m
(1.12)---4.4 and 4.3 standard errors, with the differences paired by question
and turn---and is not distinguishable from Qwen2.5-0.5B-Instruct (1.88, 1.3
standard errors) or from the control (1.91, 1.5); the only model that
significantly outperforms it in Spanish is Qwen3-0.6B (2.81, 6.6 standard
errors). Leaving aside the models of the Qwen family, Alfa 1 Instruct is
therefore the best model in the comparison at generating Spanish, and it
achieves this with 154 pretraining tokens per parameter versus 732 for
Pythia-410m and 11,111 for SmolLM2-360M-Instruct
(Table~\ref{tab:brecha_idioma}). In English the ranking is different: it only
matches Pythia-410m (0.5 standard errors) and loses to the remaining four.

The difference between languages, paired by question and turn, is $+$0.02
$\pm$0.15 for Alfa 1 Instruct: it is the only model in the comparison that
does not score worse in Spanish. The other five lose between 4.4 and 8.6
standard errors when switching language, with SmolLM2-360M-Instruct at the
extreme---1.10 in Spanish, almost the minimum of the judge's scale (1),
versus 3.01 in English. The comparison is informative about the split of the
pretraining corpus and not about absolute quality, which is low
in all six cases.

\begin{table}[H]
\centering
\footnotesize
\caption{MT-Bench by language and English$-$Spanish gap, paired by question
and turn (160 scores per cell: 80 questions $\times$ 2 turns; the
\emph{question\_id} values of the translated benchmark match those of the
original). The standard error is that of the paired differences, and $z$ is
the ratio of the mean difference to that standard error. The tokens/param.\
column is the ratio between the reported pretraining tokens and the
parameters (Table~\ref{tab:parametros_tokens}).}
\label{tab:brecha_idioma}
\renewcommand{\arraystretch}{1.2}
\begin{tabular}{l r r r c r}
\toprule
\textbf{Model} & \textbf{tokens/param.} & \textbf{ES} & \textbf{EN} &
\textbf{EN$-$ES} & \textbf{$z$} \\
\midrule
\textbf{Alfa 1 Instruct} & \textbf{154} & 1.66 & 1.68 &
$+$0.02 $\pm$0.15 & \textbf{$+$0.1} \\
\textit{Control: Qwen2.5-0.5B + our corpus} & 36,000 & 1.91 & 3.06 &
$+$1.14 $\pm$0.23 & $+$4.9 \\
\addlinespace
Pythia-410m + Tulu~v2 & 732 & 1.12 & 1.76 &
$+$0.64 $\pm$0.15 & $+$4.4 \\
SmolLM2-360M-Instruct & 11,111 & 1.10 & 3.01 &
$+$1.92 $\pm$0.22 & $+$8.6 \\
Qwen2.5-0.5B-Instruct & 36,000 & 1.88 & 3.47 &
$+$1.59 $\pm$0.22 & $+$7.1 \\
Qwen3-0.6B & 60,000 & 2.81 & 4.47 &
$+$1.64 $\pm$0.23 & $+$7.0 \\
\bottomrule
\end{tabular}
\end{table}

\FloatBarrier

In the control, IFEval-es changes little (0.202 $\rightarrow$ 0.233, 1.2
standard errors), whereas belebele goes from 27.3 to 39.9 and MT-Bench in
English from 1.68 to 3.06 with the same corpus. Therefore,
IFEval-es barely distinguishes between the two base models,
whereas reading comprehension and knowledge track the pretraining budget (80B
tokens versus 18T for Qwen2.5, Table~\ref{tab:parametros_tokens}). The
control does not allow instruction following to be attributed to the
fine-tuning corpus: Qwen2.5-0.5B-Instruct, fine-tuned with a different
corpus, obtains a similar value (0.251).

By constraint type in IFEval-es, those that the corpus exercises explicitly
are satisfied in most cases: title in delimiters 33/37 (89.2\%), JSON format
11/17 (64.7\%), and minimum number of sentences 28/52 (53.8\%). Those that
fail require transforming or duplicating the \emph{entire} output rather than
adding a local marker: all-lowercase response 1/39, two alternative responses
1/24, specified response language 0/31, exact number of paragraphs 0/27.
Adding examples of these families did not change the result, which points to
a capacity limit at this scale rather than to a gap in the corpus; this has
not been verified with ablations. The 0/10 on constrained response is due to
the benchmark's checker (see below): the model answers all ten with the
set phrase requested in the prompt.

\paragraph{Measurement conditions.}
Three conditions affect all the models in the table equally. (1) The MT-Bench
judge is a local 12B model, stricter than GPT-4: Qwen2.5-0.5B-Instruct
obtains 3.47 in English here, whereas models of 1--1.5B report 5.5--6.5 with
GPT-4; \textbf{the scores are comparable only with each other}. (2) In
IFEval-es the constrained-response instruction (10 prompts) is re-scored by
hand: the checker looks for the literal strings ``Sí.''/``No.'', whereas the
prompts ask for ``Mi respuesta es sí / no / tal vez'' (``My answer is yes /
no / maybe''); all the models in the table answer all ten with the set phrase
from the prompt except Pythia-410m, which answers two. (3) The
multiple-choice and extraction tasks are evaluated without a chat template,
as published; IFEval-es and MT-Bench use each model's own template. Mixing
the two criteria changes the figures. A fourth condition affects only
Qwen3-0.6B: it is evaluated with \texttt{enable\_thinking=False} (non-thinking mode), so
its figures do not include the extended generation budget that the model uses
by default.

\section{Conclusions}
\label{sec:conclusiones}

Alfa 1 is a model with \textasciitilde520M parameters trained from scratch
with a three-phase WSD recipe on 80B tokens on a single consumer GPU, and
Alfa 1 Instruct is its instruction-tuned variant. To the best of our
knowledge, it is the first general-purpose model below one billion
parameters, with a modern architecture and an Instruct variant, trained from
scratch with Spanish as its main language. The results of
Sections~\ref{sec:resultados} and~\ref{sec:sft} are obtained with a fraction
of the training tokens reported for the reference models (225$\times$ fewer
than Qwen2.5-0.5B, Table~\ref{tab:parametros_tokens}). The recipe preserves a
reusable stable branch from which pretraining can be continued without
repeating the compute invested.

For the base model, the highest score in Spanish in the free-form generation
evaluation, among the evaluated models of its scale, goes to Alfa 1: 6/10
versus 5 for Qwen2.5-0.5B and 3 for Qwen3-0.6B, second only to Salamandra-2B
(Table~\ref{tab:juez_llm}). On BCC-ES it obtains 48\% in knowledge and 66\%
in skills: above Qwen1.5-0.5B (42\% and 65\%), equal in knowledge and three
points lower in skills relative to Qwen2.5-0.5B (48\% and 69\%), and two and
three points below Qwen3-0.6B (50\% and 69\%). On the standard benchmarks it
outperforms Pythia-410m except on HellaSwag and falls below the three Qwen
models on all of them; compared with Salamandra-2B it is lower on MMLU and
HellaSwag and higher on GSM8K and HumanEval (Table~\ref{tab:resultados}).
For the instruction-tuned model, the control with the Qwen2.5-0.5B base
model and the same corpus leaves IFEval-es within the error and moves
belebele from 27.3 to 39.9 (Table~\ref{tab:sft_tres_bancos}): the first
metric barely changes with the base model and the second tracks the
pretraining budget, although a single control is not enough to separate the
two factors. The model satisfies most of the constraints that the corpus
exercises explicitly (title in delimiters 89.2\%, JSON format 64.7\%).

The main limitations are knowledge and common sense (34.0\% on HellaSwag,
30.9\% on MMLU), multi-step mathematical reasoning (5.4\% on GSM8K versus
36.3\% for Qwen2.5-0.5B), the functional correctness of code (5.5\% on
HumanEval versus 28.7\%) and, in Alfa 1 Instruct, solving the task and
maintaining continuity in the second turn (1.66 and 1.68 on MT-Bench): the
model complies with the requested format more often than it solves what it is
asked. The IFEval-es constraints that require transforming the entire
output---lowercase, exact number of paragraphs, specified language---remain
close to zero despite being present in the corpus, which we interpret as a
capacity limit at this scale, pending confirmation with ablations. Nor is
the contribution of WSD, of filtering, or of the enrichment of the mixture
isolated; the improvement from additional training from the stable branch is
consistent with the literature \citep{hagele2024scaling,wen2024wsd}, but has
not been verified on Alfa 1.

As future work, Alfa 1 is intended as the base of autonomous systems that
interpret instructions in Spanish without a cloud connection---vehicles and
mobile platforms with on-board navigation---and, secondarily, of
collaborative robotics: its 554~MB footprint at 8 bits fits on a board such
as the Raspberry Pi, and the stable branch makes it possible to continue
pretraining with domain corpora (electronics, control, industrial safety)
before instruction tuning. Latency and power consumption on that hardware
remain to be measured, and the model remains to be evaluated on the
command-interpretation and situated-dialogue tasks specific to that field.

\renewcommand{\refname}{References}
\begingroup
\footnotesize
\setlength{\bibsep}{1pt}

\endgroup

\end{document}